\pdfoutput=1
\documentclass[10pt,journal]{IEEEtran}
\usepackage{amsmath,amssymb,graphicx,booktabs,cite,microtype}
\usepackage[hidelinks]{hyperref}
\newif\ifanonymous
\anonymousfalse
\hypersetup{pdftitle={FedSALTO: Two-Sided Filtering for Label-Skewed Federated Learning Under Byzantine Attacks}}

\newtheorem{proposition}{Proposition}
\newcommand{\eps}{\varepsilon}
\newcommand{\norm}[1]{\lVert #1\rVert_2}
\newcommand{\sat}[1]{\left[#1\right]_0^1}

\newcommand{\EE}{\mathbb E}
\DeclareMathOperator{\med}{med}
\DeclareMathOperator{\soft}{softmax}
\DeclareMathOperator{\KL}{KL}
\newcommand{\fullfig}[3]{\begin{figure*}[!t]\centering
\includegraphics[width=\textwidth]{figures/#1.pdf}
\caption{#2}\label{#3}\end{figure*}}
\begin{document}
\title{FedSALTO: Two-Sided Filtering for Label-Skewed\\Federated Learning Under Byzantine Attacks}
\ifanonymous
\author{Anonymous Author(s)}
\else
\author{Kamran Ullah Afaq\\
{\normalsize COMSATS University Islamabad}\\
{\normalsize \texttt{kamranullahafaq@gmail.com}}}
\fi
\markboth{FedSALTO \hspace{.75em} $\cdot$ \hspace{.75em} Federated Learning Under Label Skew and Byzantine Attacks}{FedSALTO: Two-Sided Update Filtering Under Label Skew}
\maketitle
\begin{abstract}
Under severe label skew in federated learning, honest minority-class updates naturally diverge from the population consensus, whereas coordinated Byzantine attackers submitting a shared perturbation of the honest mean can appear unusually well aligned. We investigate how local objective design interacts with two-sided alignment filtering at the server. We introduce FedSALTO, which pairs a support-aware classification loss and entropy-adaptive non-target distillation with a proxy-data-free server that scores each update against backbone and full-model references, attenuates both low and excessively high alignment, and bounds update norms. Theoretically, we contrast the exact cross-entropy classifier-gradient inner product with restricted-softmax orthogonality on disjoint supports and derive an exact selective-attenuation identity characterizing when upper-tail filtering reduces any subset's normalized weight. Across five paired CIFAR-100 partitions, switching to support-aware training under sign reversal reduces macro recall by 7.58 percentage points (pp) under ordinary averaging but improves it by 7.50 pp under the proposed server---a 15.08 pp co-design interaction present in every seed. Under coordinated ALIE mean-shift attacks, two-sided filtering improves over a fixed lower gate in all five seeds, lifting overall three-condition macro recall to 18.42\% versus 12.25\% for FedAvg (with a simpler MAD-only bandwidth reaching 18.62\%). Two-seed transfer studies further show a 19.65 pp gain under amplified sign reversal on 50-client CIFAR-10 alongside a clean-data trade-off on PathMNIST, demonstrating why client objectives and robust aggregators must be co-designed and evaluated jointly across clean and attacked regimes.
\end{abstract}

\section{Introduction}
\IEEEPARstart{A}{ client} that observes only two of a hundred classes has a peculiar role in federated classification. It may hold nearly all examples of one class. Yet ordinary cross-entropy updates all hundred classifier rows, including the 98 for which the client has no positive examples. A server that trusts the most typical update can compound this asymmetry by reducing the weight of the very client that provides the missing supervision.

The opposite failure is also possible. Several clients can submit a common perturbation of the honest mean \cite{alie}. Individual honest updates contain local variation, whereas the shared update averages much of it away. Under label skew the shared update can therefore score \emph{above} the honest clients on a directional agreement test. A rule that rewards every increase in alignment has no way to distinguish this case from useful agreement.

These observations motivate a question about two decisions usually evaluated separately. \emph{Does changing which labels contribute to local gradients also change which server rule works under attack?} A comparison against federated averaging (FedAvg) \cite{avg} alone cannot answer it. That comparison changes both the vectors the server receives and the way it combines them.

We study the question with \emph{FedSALTO}, short for federated \textbf{S}upport-\textbf{A}ware \textbf{L}earning with \textbf{T}wo-sided \textbf{O}utlier filtering. Clients restrict the supervised loss to locally observed labels when at least two are present. They retain information about other labels by matching a frozen global teacher. The server downweights low and unusually high alignment, clips long updates, and limits the weight advantage of large clients. It uses no server training set, client label histograms, or prescribed number of attackers.

The central result is a reversal. Under unit sign flipping on CIFAR-100, support-aware training reduces recall relative to ordinary cross-entropy in all five seeds with averaging and increases it in all five with the proposed server. The estimated interaction is 15.08 percentage points (pp). A second comparison narrows the question to the directional rule. Here the largest consistent improvement occurs under a coordinated mean shift. The two comparisons have different interpretations because the full server also changes clipping, history, and sample weighting.

Our contributions are threefold. First, we formulate FedSALTO's coupled client and server rules---including a soft absent-class scaling branch for single-label clients where strictly restricted softmax loses its supervised gradient---without server proxy data, client label histograms, or a known attacker budget. Second, we establish an exact classifier-gradient inner-product identity contrasting ordinary cross-entropy with restricted softmax on disjoint label supports, and derive an exact selective-attenuation law governing when upper-tail filtering reduces any group's normalized weight. Third, we isolate the effects of the client objective, server rule, and directional band in matched-seed factorial experiments on CIFAR-100, corroborated by round-level telemetry and transfer studies on 50-client CIFAR-10 and PathMNIST.

\fullfig{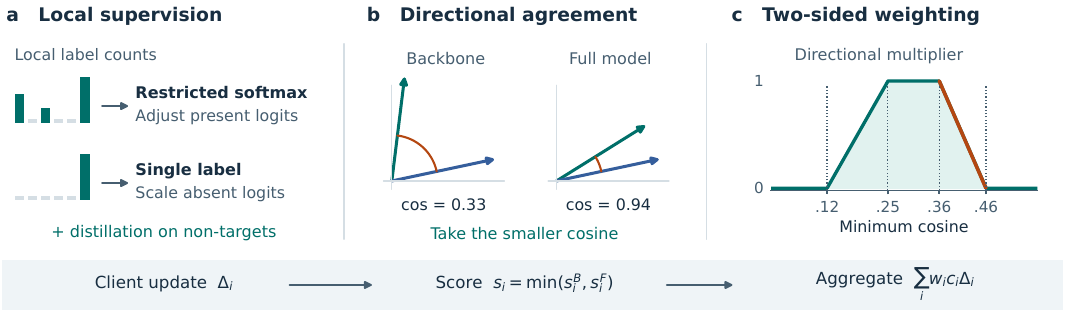}{One round of FedSALTO, illustrated with schematic counts and directions. (a) The two client branches use different supervised losses. Both can distill the teacher's distribution over labels other than the target. (b) Each green update direction is compared with a blue reference in the corresponding parameter space. (c) An illustrative score median of 0.24 and median absolute deviation of 0.02 give a lower endpoint of 0.12 and an upper shoulder of 0.36. The multiplier reaches zero at 0.46. The example score of 0.33 passes without directional attenuation.}{fig:method}

\section{Related Work}
\subsection{Learning With Incomplete Label Support}
Client drift motivates control variates in SCAFFOLD \cite{scaffold}. At the classifier, FedRS scales logits for missing classes \cite{rs}, while logit adjustment \cite{menon} and FedLC \cite{lc} modify class competition through frequency-dependent shifts. FedNTD preserves relative predictions among non-target classes \cite{ntd}. FedVLS distinguishes classes absent from a client and addresses their suppression \cite{vls}. The distinction between \emph{absent} and \emph{non-target} matters here. Our supervised term usually excludes the former, but distillation includes every non-target class, even one frequently observed locally. The local label entropy sets its strength. These components build on the cited methods. Our question concerns their joint behavior with a server that uses the resulting update directions.

\subsection{Robust Aggregation and Label Skew}
Krum uses distances among updates \cite{krum}, and robust coordinate estimators include medians and trimmed means \cite{yin}. Attacks based on small coordinated deviations \cite{alie} and inner products \cite{ipm} expose different failure modes. Nearest-neighbor mixing can reduce heterogeneity before robust aggregation \cite{nnm}. The FedRo analysis addresses local steps and subsampling \cite{ro}, both relevant when the realized attacker count varies by round.

BOBA directly addresses label skew by fitting an affine subspace and using server examples to constrain label distributions \cite{boba}. FLTrust obtains a reference from a trusted root dataset \cite{trust}. FedSALTO constructs references from incoming updates and their history. This removes a data requirement at the cost of allowing participants to influence the reference itself.

\subsection{Scoring and Weighting Updates}
FoolsGold uses similarity across client histories to identify coordinated identities \cite{fools}. Our upper ramp instead tests a single update against two cohort references. FedAWA optimizes weights using client vectors \cite{awa}, and Parsa et al.\ study learnable weights under Byzantine behavior \cite{parsa}. A close statistical comparator is the median absolute deviation (MAD) rule of Kang et al.\ \cite{kang}, which screens cosine distances from a coordinate median. Two-sided deviation filtering therefore has prior art. Our rule operates on two views of normalized model \emph{changes}, incorporates history, and uses continuous ramps. The experiments separate two choices of bandwidth and test what changes when the same rule receives gradients from a different client objective.

\section{Setting and Method}
\subsection{Protocol and Threat Model}
There are $K$ clients, $C$ classes, and $R$ communication rounds. Client $i$ has $n_i>0$ samples, empirical label frequencies $p_{ic}$, and support $S_i=\{c:p_{ic}>0\}$. At round $t$, a trusted server sends $\theta_t$ to a cohort $I_t$ of size $m$. Each participant returns one parameter change $\Delta_i=\theta_{i,t}^{\mathrm{local}}-\theta_t$. We omit $t$ on within-round quantities. The server knows the sample counts and assumes they are accurate. Labels and frequencies stay local.

A fixed set of participants can corrupt their local labels or replace their updates. Some evaluated attacks use all current honest updates. Identities, cohort sampling, and sample counts are outside the attacker's control. We assume finite vectors and a server that can examine individual submissions. Ordinary sum-only secure aggregation \cite{secure} would hide the signals this implementation needs. Our tests concern untargeted degradation of classification, with no claim about targeted backdoors or arbitrary adaptive adversaries.

\subsection{Support-Aware Local Training}
Let $z$ be the student logits for an augmented example with label $y$ and $z^0$ the frozen round-start model's logits on the same input. For $|S_i|\geq2$, write $b_{ic}=\tfrac12\log(p_{ic}+\eps)$ on the support, with $\eps=10^{-12}$. We use
\begin{equation}
 \ell_i^{\mathrm{sup}}(z,y)=-\log
 \frac{\exp(z_y+b_{iy})}{\sum_{c\in S_i}\exp(z_c+b_{ic})}.
 \label{eq:ce}
\end{equation}
Adding the log-frequency term increases frequent classes' contribution to the training denominator at equal logits. It need not be estimated at inference. For $S_i=\{y\}$, the ratio in \eqref{eq:ce} would be one for every $z$. We instead compute full cross-entropy on logits $a_c z_c$ with $a_y=1$ and $a_c=1/2$ for $c\ne y$.

Write $P_y(z)=\soft(z_{-y}/T)$, where the subscript removes only the current target. With $T=2$, define
\begin{gather}
 H_i=-\sum_{c\in S_i}p_{ic}\log p_{ic},\quad
 \lambda_i=\max\{0,1-H_i/\log C\},\label{eq:h}\\
 \ell_i=\ell_i^{\mathrm{sup}}+
 \lambda_i T^2 \KL\big(P_y(z^0)\,\Vert\,P_y(z)\big).
 \label{eq:loss}
\end{gather}
The implementation skips distillation if $\lambda_i\leq10^{-4}$. At uniform full support the bias is constant and $\lambda_i=0$, so the local loss reduces to cross-entropy. Server weights can still differ from FedAvg.

\subsection{Agreement in Two Parameter Spaces}
Let $P_B$ select the backbone and $P_F$ be the identity on all parameters. Set $N(v)=v/(\norm{v}+\eps)$. For each $j\in\{B,F\}$, compute
\begin{align}
 u_i^j &= N(P_j\Delta_i),&
 r_0^j &= N\big(\med_{\rm coord}\{u_i^j:i\in I_t\}\big).
 \label{eq:ref}
\end{align}
Coordinate medians use the midpoint of the two central values when $m$ is even. With history $h_t$ and $\norm{P_jh_t}>\eps$, use $r^j=N(0.65r_0^j+0.35N(P_jh_t))$. Otherwise use $r_0^j$. The score is
\begin{equation}
 s_i=\min_{j\in\{B,F\}}\langle u_i^j,r^j\rangle .
 \label{eq:score}
\end{equation}
Fig.~\ref{fig:method} illustrates the two views. A small value in either view lowers the score. The upper filter requires high agreement in both views. These views share coordinates and need not provide independent evidence.

\subsection{A Soft Band on Alignment}
All scalar medians below use the \emph{lower} central order statistic for even $m$. Let $s=\med_i s_i$, $a=\med_i |s_i-s|$, and
\begin{align}
 b&=\max\{0.5s,3a\},&
 d_-&=\max\{0,s-b\},&
 d_+&=s+b.\label{eq:width}
\end{align}
With $\sat{x}=\min(1,\max(0,x))$, define
\begin{align}
 L_i&=\sat{\frac{s_i-d_-}{\max(0.25-d_-,0.10)}},\nonumber\\
 U_i&=\sat{\frac{d_++0.10-s_i}{0.10}}.\label{eq:gate}
\end{align}
The product $L_iU_i$ can suppress both tails. In particular, $d_+$ marks the start of the downward ramp. Scores in $(d_+,d_++0.10)$ retain some upper weight. The ramps may overlap. At the opposite extreme, if $s\geq 2/3$ then $d_+\geq1.5s\geq1$ and the upper factor is identically one. A strongly aligned majority can therefore deactivate upper filtering.

\subsection{Magnitude Control and State Update}
Let $M=\med_i\norm{\Delta_i}$ and define
\begin{align}
 c_i&=\min\left\{1,\frac{1.5M}{\norm{\Delta_i}+\eps}\right\},&
 v_i&=c_i\Delta_i,\label{eq:clip}\\
 \rho_i&=\sqrt{n_i}\,c_i^2 L_iU_i,&
 w_i&=\frac{\rho_i}{\sum_{k\in I_t}\rho_k+\eps}.\label{eq:w}
\end{align}
If every $\rho_i$ is zero, the server first replaces $\rho_i$ by $\sqrt{n_i}c_i^2$ and then normalizes. When $M=0$ this gives a zero update. Otherwise the server takes
\begin{align}
 A_t&=\sum_{i\in I_t} w_i v_i,&
 \theta_{t+1}&=\theta_t+A_t.\label{eq:step}
\end{align}
History starts empty, with $h_1=A_0$ after the first round and $h_{t+1}=0.7h_t+0.3A_t$ thereafter. It changes the reference only. Adding it to the server step as momentum would implement a different algorithm.

\begin{figure}[!t]
\centering
\footnotesize
\hrule height 0.8pt
\vspace{2pt}
\noindent\textbf{Algorithm 1}~~FedSALTO at Communication Round $t$\par
\vspace{2pt}
\hrule height 0.4pt
\vspace{3pt}
\begin{tabular}{@{}r@{\hspace{6pt}}p{.91\columnwidth}@{}}
\multicolumn{2}{@{}p{.97\columnwidth}@{}}{\textbf{Input:} Global model $\theta_t$, history $h_t$ (empty at $t=0$), cohort size $m$, local epochs $E$.}\\
\multicolumn{2}{@{}p{.97\columnwidth}@{}}{\textbf{Output:} Updated model $\theta_{t+1}$ and history $h_{t+1}$.}\\[2pt]
1: & Sample cohort $I_t \subset \{1,\dots,K\}$ of size $m$ without replacement and broadcast $\theta_t$.\\
2: & \textbf{for} each client $i \in I_t$ \textbf{in parallel do}\\
3: & \quad Compute local support $S_i$, frequencies $p_i$, and $\lambda_i$ via \eqref{eq:h}; freeze teacher $z^0$ at $\theta_t$.\\
4: & \quad Train locally for $E$ epochs with \eqref{eq:loss} (using soft scaling if $|S_i|=1$) and upload $\Delta_i = \theta_{i,t}^{\mathrm{local}} - \theta_t$.\\
5: & \textbf{end for}\\
6: & \textbf{Server:} For $j \in \{B,F\}$, form $r_0^j$ via \eqref{eq:ref}, blend $h_t$ if available, and compute $s_i$ via \eqref{eq:score}.\\
7: & Compute scalar medians $(s,a)$, band $(d_-,d_+)$ via \eqref{eq:width}, ramps $(L_i,U_i)$ via \eqref{eq:gate}, and norm clips $c_i$ via \eqref{eq:clip}.\\
8: & Compute $\rho_i = \sqrt{n_i}c_i^2 L_i U_i$; if $\sum_i \rho_i = 0$, fall back to $\rho_i = \sqrt{n_i}c_i^2$.\\
9: & Normalize $w_i$ via \eqref{eq:w}, aggregate $A_t = \sum_{i\in I_t} w_i c_i \Delta_i$, set $\theta_{t+1} = \theta_t + A_t$, and update $h_{t+1}$.
\end{tabular}
\vspace{3pt}
\hrule height 0.8pt
\label{alg:fedsalto}
\end{figure}
Algorithm~1 summarizes one communication round. For $d$ parameters the coordinate sorts cost $O(dm\log m)$ time and require $O(dm)$ working memory in the implementation. Clipping, scoring, and summation take $O(dm)$ time. A client with active distillation performs one extra forward pass per batch. No additional communication round is required.

\section{From Label Support to Group Weight}
\subsection{Which Classifier Rows Interact?}
Consider a linear classifier $W$ on features $x$. For ordinary cross-entropy with predictions $\pi$, the row gradient for class $c$ is $(\pi_c-\mathbf 1\{c=y\})x^\top$. Hence a locally absent class receives a positive logit derivative on every example. Averaging feature vectors across examples can change the sign of any weight derivative.

\begin{proposition}[Classifier-gradient opposition vs.\ support orthogonality]\label{prop:grad}
Consider a linear classifier $W$ on features $x_i,x_j$ with softmax probabilities $\pi_i,\pi_j$ for examples labeled $y_i=a$ and $y_j=b$ ($a\neq b$).
\begin{enumerate}
\item Under ordinary cross-entropy, the Frobenius inner product of the classifier gradients $g_i^{\mathrm{CE}}=(\pi_i-e_a)x_i^\top$ and $g_j^{\mathrm{CE}}=(\pi_j-e_b)x_j^\top$ satisfies
\begin{equation}
 \langle g_i^{\mathrm{CE}}, g_j^{\mathrm{CE}} \rangle = \langle x_i, x_j \rangle \big(\pi_i^\top \pi_j - \pi_{i,b} - \pi_{j,a}\big).
 \label{eq:ce_inner}
\end{equation}
In particular, whenever $\langle x_i, x_j\rangle > 0$ and $\pi_i^\top\pi_j < \pi_{i,b}+\pi_{j,a}$ (for instance, at uniform predictions where $\pi_i^\top\pi_j-\pi_{i,b}-\pi_{j,a}=-1/C<0$), ordinary cross-entropy induces strictly negative alignment between disjoint-class updates.
\item Let clients $i,j$ each observe at least two labels. Under restricted softmax \eqref{eq:ce}, the Frobenius inner product of their supervised classifier gradients has contributions only from $S_i\cap S_j$ and vanishes identically for disjoint supports ($S_i\cap S_j=\emptyset$), including for averages over local batches.
\end{enumerate}
\end{proposition}
\begin{IEEEproof}
For (1), $\langle g_i^{\mathrm{CE}}, g_j^{\mathrm{CE}}\rangle = \mathrm{tr}\big(x_i(\pi_i-e_a)^\top(\pi_j-e_b)x_j^\top\big) = \langle x_i,x_j\rangle (\pi_i^\top\pi_j - \pi_{i,b} - \pi_{j,a} + e_a^\top e_b)$, and $e_a^\top e_b = 0$ for $a\neq b$. For (2), extend the restricted softmax by zero outside $S_i$ and call it $\tilde\pi_i$. Differentiating gives row $c$ equal to $(\tilde\pi_{ic}-\mathbf 1\{c=y\})x^\top$; since $y\in S_i$, every row outside $S_i$ vanishes, and batch averaging preserves these zeros. Hence a row contributes to the Frobenius product only when $c\in S_i\cap S_j$.
\end{IEEEproof}
Proposition~\ref{prop:grad} isolates why standard cross-entropy pushes disjoint honest specialists into negative classifier-head alignment and how \eqref{eq:ce} removes that cross-class opposition. Distillation, the singleton branch, backbone gradients, weight decay, and multi-step local updates fall outside this single-step head identity, so empirical evaluation remains necessary to verify net alignment gains.

\subsection{When Does Upper Filtering Remove Group Weight?}
Fix one realized cohort, including all vectors, references and lower factors. Compare the server with and without $U_i$, leaving everything else fixed. This within-round comparison isolates a different quantity from training two models for $R$ rounds. For the analysis, take exact normalization on positive sums and exclude fallback rounds. Let
\begin{equation}
 q_i=\frac{\sqrt{n_i}c_i^2 L_i}{\sum_k\sqrt{n_k}c_k^2 L_k},
 \quad Z=\sum_i q_iU_i>0,\quad w_i=q_iU_i/Z.
 \label{eq:q}
\end{equation}
Treat a client index as a random variable with probabilities $q_i$. Let $G$ be any subset, $p=\sum_{i\in G}q_i\in(0,1)$, and $u_G,u_{\bar G}$ the conditional means of $U_i$ inside and outside $G$. The subset can be attackers or honest clients carrying a rare label.

\begin{proposition}[Selective attenuation]\label{prop:mass}
For $p'=\sum_{i\in G}w_i$, the change in group weight is
\begin{equation}
 p'-p=\frac{p(1-p)}{Z}(u_G-u_{\bar G}).
 \label{eq:mass}
\end{equation}
Writing $A_q=\sum_i q_iv_i$ and $A_w=\sum_i w_iv_i$, the change in the aggregate satisfies
\begin{align}
 A_w-A_q&=\frac{\EE_q[(U-Z)v]}{Z},\label{eq:cov}\\
 \norm{A_w-A_q}&\leq 3M(1-Z).\label{eq:move}
\end{align}
\end{proposition}
\begin{IEEEproof}
Substitute $Z=pu_G+(1-p)u_{\bar G}$ into $p'=pu_G/Z$ and subtract $p$. Direct subtraction of the vector sums gives \eqref{eq:cov}. For $Z<1$, let $A_r$ average $v_i$ with weights $q_i(1-U_i)/(1-Z)$. Then $A_q=ZA_w+(1-Z)A_r$. Both averages have norm at most $1.5M$ by \eqref{eq:clip}, giving \eqref{eq:move} by the triangle inequality. If $Z=1$ all positive-weight vectors are retained.
\end{IEEEproof}
Thus the upper filter reduces attacker weight exactly when attackers retain a smaller fraction than the complement. Even a reduction in every attacker's raw weight need not suffice. If $p=0.2$, $u_G=0.8$, and $u_{\bar G}=0.4$, normalization increases the group's share to $1/3$. The same identity explains how filtering can remove supervision when an honest class specialist has unusually high agreement. The bound leaves the direction relative to a clean objective undetermined.

\subsection{Clipping, Coverage, and Failure Cases}
With a strict honest majority $M$ cannot exceed the largest honest norm. For an update with $\norm{\Delta_i}=\gamma(1.5M)$, $\gamma>1$ and $M>0$, the magnitude of its contribution to the \emph{unnormalized} numerator is at most $1.5M\sqrt{n_i}/\gamma^2$. This follows from $c_i\leq1/\gamma$ and $\norm{v_i}\leq1.5M$. Normalization can offset the factor if other weights also shrink. More generally the norm of the weighted group contribution is at most $1.5Mp'$, irrespective of direction. None of these bounds prevents a coordinated in-band attack from changing the reference, poisoning history, or dominating the remaining mass. An all-zero directional gate triggers a fallback that disables directional protection.

\section{Experimental Design}
\subsection{Endpoints and Evidence}
We use the final global model on the official test split. If $r_c$ is the percentage of examples of class $c$ classified correctly, the primary endpoint is macro recall $C^{-1}\sum_c r_c$. The secondary endpoint is $\min_c r_c$. We compute the minimum inside each run before averaging. For balanced CIFAR test sets macro recall equals accuracy. On PathMNIST it gives each tissue class the same weight independent of frequency.

Table~\ref{tab:design} describes the 245 runs of the revised implementation. They span 22,900 federated rounds. Seeds are 42, 123, 777, 2025, and 2026 for CIFAR-100, and 2025 and 2026 for both extensions. Within each suite seeds index matched initializations and data partitions, and specify participation where applicable. Earlier development runs used a hard-mask client rule that motivated the singleton branch and band design; to maintain strict version hygiene, we report those earlier runs separately in Section~\ref{sec:history} rather than pooling them with the revised implementation.

\begin{table}[!t]
\centering\caption{Revised experiments. $N$ counts training examples. $m/K$ is participation, $R$ rounds, and $E$ local epochs. Runs count method, condition, and seed combinations.}
\label{tab:design}
\footnotesize\setlength{\tabcolsep}{4pt}
\begin{tabular*}{\columnwidth}{@{\extracolsep{\fill}}lrrrrrr@{}}
\toprule
Dataset & $N$ & $m/K$ & $R$ & $E$ & Seeds & Runs\\
\midrule
CIFAR-100 &20,000&10/10&100&1&5&165\\
CIFAR-10 &45,000&10/50&100&2&2&40\\
PathMNIST &18,000&10/10&60&1&2&40\\
\bottomrule
\end{tabular*}
\end{table}

\begin{table*}[!t]
\centering
\caption{CIFAR-100 final macro recall (\%). Cells show mean $\pm$ sample SD over five matched seeds. The last two columns average all three conditions and the two attacks, respectively. Bold marks the largest mean per column. Every recorded minimum class recall is zero.}
\label{tab:main}
\small\renewcommand{\arraystretch}{1.09}
\begin{tabular*}{.91\textwidth}{@{\extracolsep{\fill}}lcccrr@{}}
\toprule
Client and server & Clean & Sign flip ($-1$) & ALIE & All & Attack\\
\midrule
FedAvg & 16.20$\pm$0.43 & 8.58$\pm$1.33 & 11.97$\pm$0.71 & 12.25 & 10.27 \\
VLS variant & 14.65$\pm$0.48 & 7.67$\pm$1.32 & 11.89$\pm$0.35 & 11.40 & 9.78 \\
MZ-model & 16.08$\pm$0.63 & 13.42$\pm$0.74 & 13.36$\pm$0.89 & 14.29 & 13.39 \\
MZ-$\Delta$ & 16.25$\pm$0.40 & 10.09$\pm$1.29 & 14.86$\pm$0.67 & 13.74 & 12.48 \\
\midrule
SA + Avg & 19.61$\pm$0.33 & 1.00$\pm$0.00 & 14.18$\pm$5.17 & 11.60 & 7.59 \\
CE + fixed & 14.57$\pm$0.70 & 9.87$\pm$1.10 & 1.50$\pm$0.39 & 8.65 & 5.68 \\
CE + band & 14.39$\pm$0.78 & 9.94$\pm$1.87 & 13.35$\pm$1.34 & 12.56 & 11.64 \\
\midrule
SA + fixed & 19.56$\pm$0.35 & 14.44$\pm$6.68 & 12.00$\pm$5.64 & 15.33 & 13.22 \\
SA + ratio & 19.48$\pm$0.45 & 17.24$\pm$0.73 & 18.31$\pm$0.87 & 18.34 & 17.78 \\
SA + MAD & \textbf{19.82}$\pm$0.54 & \textbf{17.65}$\pm$0.86 & \textbf{18.38}$\pm$0.96 & \textbf{18.62} & \textbf{18.02} \\
FedSALTO & 19.51$\pm$0.40 & 17.44$\pm$0.72 & 18.32$\pm$1.08 & 18.42 & 17.88 \\
 
\bottomrule
\end{tabular*}
\end{table*}

\fullfig{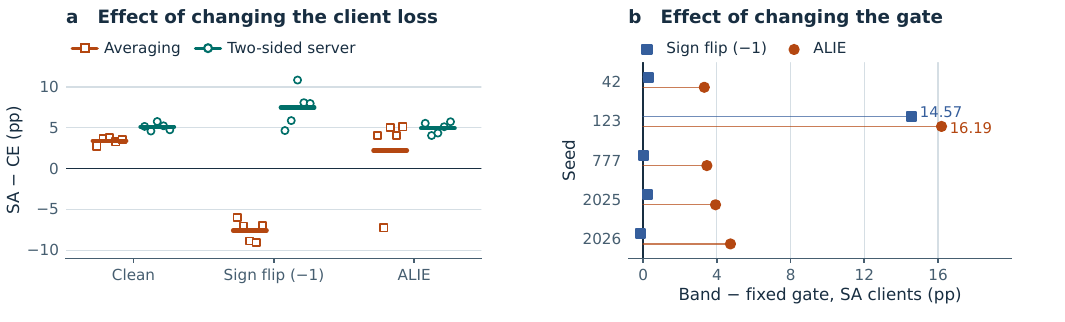}{Paired CIFAR-100 contrasts. (a) Each marker is one seed's change from CE to SA, holding the server fixed. Horizontal strokes give means. Sign reversal separates the two sets of points on opposite sides of zero. (b) The client is now fixed to SA. Moving from the fixed lower rule to the band improves all five ALIE runs. Seed 123 accounts for nearly the entire mean improvement under sign reversal.}{fig:paired}

\subsection{Data, Model, and Optimization}
We use CIFAR-10 and CIFAR-100 \cite{cifar} and the nine-class colorectal histology patch dataset PathMNIST \cite{med}. The clients are artificial partitions of training examples. We simulate neither patient boundaries nor separate hospitals. Each class is split among clients using an independent symmetric Dirichlet draw with concentration 0.1 per client, following the label-skew construction of Hsu et al.\ \cite{hsu}. Each class contributes 200, 4,500, and 2,000 examples in the respective rows of Table~\ref{tab:design}.

We train a ResNet-18 \cite{resnet} from scratch with group normalization \cite{gn}, a stride-one $3\times3$ stem, and no initial max pooling. Local SGD uses batch size 64, momentum 0.5, weight decay $5\times10^{-4}$, and gradient norm clipping at 5. We reset optimizer state for every client visit. The learning rate for $t=0,\ldots,R-1$ is $\max\{0.0005,0.005(1+\cos(\pi t/R))\}$. Appendix~\ref{app:repro} gives preprocessing and sampling details.

\subsection{Attacks}
The designated clients are indices 4 and 5 for $K=10$ and indices 0 through 9 for $K=50$, using zero-based indexing. Clean runs leave these clients unchanged. In attack runs only selected designated clients act. Let $\mu_H$ and $\sigma_H$ denote the coordinate mean and population standard deviation of selected honest deltas.
\begin{itemize}
\item \emph{Sign reversal} replaces each attacker's own change by $-\Delta_i$ or $-3\Delta_i$, as indicated.
\item \emph{ALIE-style mean shift} sends the same $\mu_H-1.5\sigma_H$ from each attacker. This full-information stress test fixes the scale instead of estimating it as in the original threat model \cite{alie}. We abbreviate it to ALIE throughout the results.
\item \emph{Fixed-angle perturbation} uses $e=N(\mu_H)$, $v=-\Delta_{h_1}$ for the first selected honest client in sorted order, and $z=N(v-\langle v,e\rangle e)$. Each attacker sends the honest median norm times $0.28e+0.96z$. The construction targets a fixed cosine with the honest mean when the directions are nondegenerate. It never evaluates \eqref{eq:score} or the realized gate.
\item \emph{Label reversal} replaces $y$ by $C-1-y$ locally and recomputes the label frequencies. For odd $C$ the center label remains unchanged.
\end{itemize}

\subsection{Comparisons and Statistical Unit}
The factorial experiment crosses ordinary cross-entropy (CE) and support-aware training (SA) with sample-weighted averaging (Avg) and the complete server (band). The \emph{fixed} server keeps both references, history, clipping, and square-root weights but replaces $L_iU_i$ by $\sat{s_i/0.25}$. Both its lower ramp and upper behavior can differ. The \emph{ratio} and \emph{MAD} variants set $b=0.5s$ and $b=3a$, respectively, in \eqref{eq:width}. We also evaluate local implementations of vacant-class training, modified Z-score filtering, and nearest-neighbor mixing, detailed in Appendix~\ref{app:compare}. Their labels identify the actual implementations.

We recompute means from per-seed percentages stored to two decimals and use sample standard deviations (SD). Displayed ties at the rounding boundary round away from zero. We weight conditions equally within a suite, excluding clean runs only for attack means. Contrasts match seeds before averaging. Conditions reuse the same seeds, so 15 paired cells provide five seed blocks. We give individual contrasts and leave-one-seed-out sensitivity. For scale, five positive signs in five independent symmetric-null pairs correspond to an exact two-sided sign-test probability of $2/2^5=0.0625$; we emphasize effect sizes, seed-level consistency, and leave-one-seed-out sensitivity rather than relying on thresholded $p$-values.

\fullfig{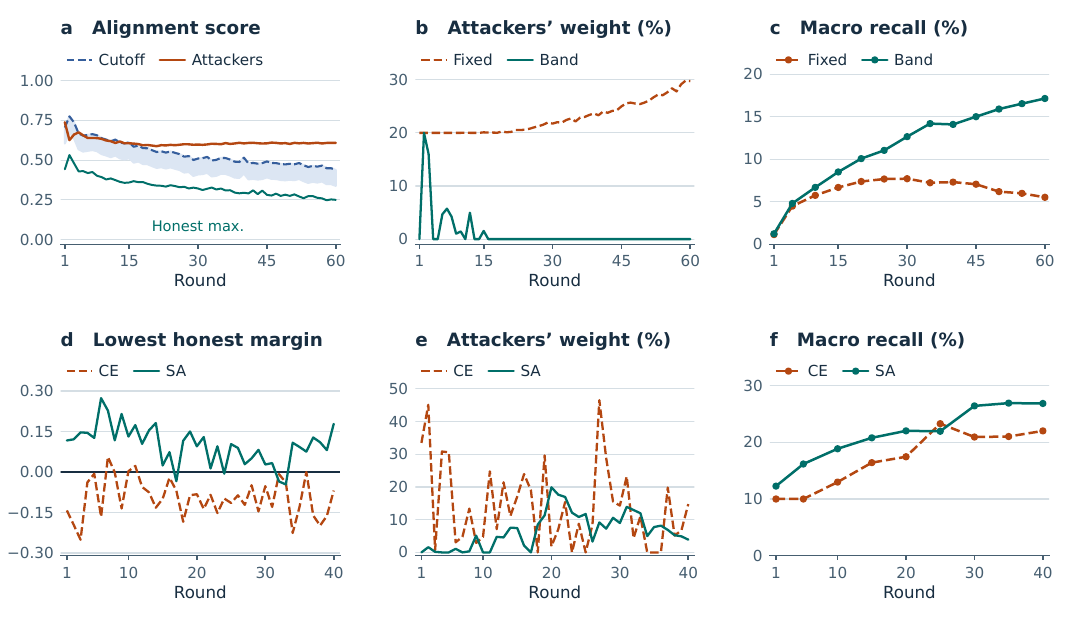}{Two development examples with separate training paths. Top row, CIFAR-100 under ALIE (seed 123). The common attacker score exceeds the highest honest score in every round of the band run. Shading shows the taper ending at the dashed cutoff. Bottom row, CIFAR-10 under unit sign reversal (seed 42). The server is held fixed while the local loss changes. Panel (d) plots $\min_{i\in H}s_i-d_-$ for the selected honest set $H$. Nonpositive values put at least one honest update below or at the lower threshold. Weights precede final vector clipping. Recall is measured at round 1 and every fifth round.}{fig:trace}

\section{Results on CIFAR-100}\label{sec:main}
\subsection{The Client Effect Changes Sign}
In Table~\ref{tab:main}, FedSALTO exceeds FedAvg by 3.31 pp on clean data, 8.86 pp under sign reversal, and 6.36 pp under ALIE. All 15 paired differences are positive. Averaging first within each seed yields gains of 5.87, 6.20, 5.95, 5.68, and 7.17 pp. The mean is 6.17 pp with a paired SD of 0.59 pp. Restricting the comparison to attacks gives 17.88\% versus 10.27\%.

The factorial comparison explains why this overall gain is insufficient to characterize the method. Under ordinary averaging, SA improves clean recall by 3.41 pp, yet sign reversal reduces SA to exactly 1.00\% in every seed. That is the macro recall of a constant predictor on 100 classes. The saved endpoints cannot establish whether predictions were constant. Under the band server, SA exceeds CE by 7.50 pp in the same attack. As Fig.~\ref{fig:paired}(a) shows, this sign change is present for every matched seed.

Let $Y_{a,b}$ be one seed's macro recall for client $a$ and server $b$. For a reference server $r$ define
\begin{align}
 I(r)={}&(Y_{\mathrm{SA,band}}-Y_{\mathrm{CE,band}})\nonumber\\
 &-(Y_{\mathrm{SA},r}-Y_{\mathrm{CE},r}).
 \label{eq:interaction}
\end{align}
Table~\ref{tab:int} shows that the sign and magnitude depend on which server features vary. For $r=\mathrm{Avg}$, all three mean interactions are positive. Replacing Avg by the fixed gate retains clipping, reference construction, history, and size weighting. Under ALIE this second interaction becomes negative. CE gains 11.85 pp from changing the gate, while SA gains 6.33 pp. The larger gain with CE is compatible with higher final performance for SA, since CE starts from 1.50\% under the fixed rule.

\begin{table}[!t]
\centering
\caption{Client effect and interaction (pp). The first two columns show SA minus CE. Parentheses count positive seed-level interactions out of five.}
\label{tab:int}
\footnotesize
\begin{tabular*}{\columnwidth}{@{\extracolsep{\fill}}lrrrr@{}}
\toprule
Condition & Avg & Band & $I(\mathrm{Avg})$ & $I(\mathrm{fixed})$\\
\midrule
Clean & $+3.41$ & $+5.12$ & $+1.71$ (5) & $+0.13$ (4) \\
Flip $-1$ & $-7.58$ & $+7.50$ & $+15.08$ (5) & $+2.94$ (3) \\
ALIE & $+2.22$ & $+4.97$ & $+2.76$ (4) & $-5.53$ (1) \\
 
\bottomrule
\end{tabular*}
\end{table}

\subsection{Which Part of the Gate Matters?}
With SA clients, the clean mean changes by $-0.05$ pp from the fixed rule to the band. Under sign reversal the corresponding mean improvement is 3.00 pp but the median is only 0.24 pp. The five gains are $0.30$, $14.57$, $0.01$, $0.24$, and $-0.12$ pp. Omitting seed 123 leaves 0.11 pp. Under ALIE the gains are $3.32$, $16.19$, $3.46$, $3.93$, and $4.74$ pp, with a median of 3.93 pp. Leaving out any one seed gives a mean between 3.86 and 7.08 pp. Thus the two attacks provide different evidence for changing the gate even though both have positive mean changes.

Comparing the two bandwidth branches in \eqref{eq:width} reveals a close margin on CIFAR-100: the MAD-only rule ($b=3a$) averages 18.62\%, followed by the combined band at 18.42\% and the ratio-only rule ($b=0.5s$) at 18.34\%. MAD-only edges out the combined band in 12 of 15 paired cells and across seed averages by 0.15--0.26 pp, making it a strong, simpler candidate for future benchmarks. We retain the combined band as our reference specification because it is the configuration evaluated across all three suites and safeguards against overly narrow MAD widths when cohort scores cluster tightly (Section~\ref{sec:extension}-C).

\subsection{Coverage--Robustness Trade-Off Under Extreme Skew}
Across all 165 CIFAR-100 runs---including every baseline and clean run---at least one class ends with zero recall. Inspecting the data-generating process reveals a structural benchmark cause. We replayed the partition counts from the sampler with NumPy 2.3.5, advancing the generator through the same pool permutations. For the five seeds, the two designated clients together hold at least 90\% of the training examples for 5, 2, 5, 4, and 3 classes, respectively. In seed 123 they hold all examples of class 16, split 155 and 45. Under attack no honest participant in this reconstruction has a positive example of that class.

This observation identifies a trade-off. A server can suppress a poisoned signal and simultaneously lose the only direct supervision for a class. The reconstruction uses the original sampler code, without original partition hashes or per-class prediction logs. It cannot identify the missed class in a trained model, explain the whole seed effect, or explain why clean runs also miss classes.

\subsection{A Round-Level Example of Excessive Agreement}
The top row of Fig.~\ref{fig:trace} records information absent from the final endpoint files. In a 60-round CIFAR-100 run with the fixed gate, the average attacker score is 0.752 versus 0.237 for honest clients. Mean normalized attacker weight is 22.77\% and reaches 29.83\% at round 59. With the band, mean attacker weight is 0.99\%. At recorded precision, the attacker score exceeds $d_+$ in 59 rounds. It reaches the outer cutoff in 51, all with zero logged weight. The other eight are in the taper and retain positive weight. At round 60 the two macro recalls are 5.54\% and 17.16\%, respectively.

The honest maximum stays below $d_+$ in all 60 band rounds. Both attackers score above that maximum every time. Thus $U_i=1$ for every honest update, while the attackers have $U_i<1$ in 59 rounds. By Proposition~\ref{prop:mass}, on each of those rounds with positive pre-filter mass for both groups the upper factor necessarily reduces the attackers' share. This conclusion uses the score extrema. It does not require treating two independently trained models as if they had received identical vectors.

The development traces use the earlier implementation and a 100-round learning-rate horizon. An additional single-seed development control retained the adaptive lower ramp in both runs. Its round-100 ALIE recalls were 1.44\% with $U_i=1$ and 18.19\% with the upper ramp. Only notebook records survive for this pair. It motivates a replicated control but cannot establish a five-seed effect of $U_i$ alone. Moreover, the logged weights alone do not determine the magnitude or direction of the aggregate contribution in \eqref{eq:step}.

\subsection{When Honest Updates Cross the Cutoffs}
The lower row of Fig.~\ref{fig:trace} changes the client objective at a fixed band server. On 5,600 CIFAR-10 images split among ten clients, at least one honest score is at or below $d_-$ in 37 of 40 CE rounds and 4 of 40 SA rounds. The mean attacker weight falls from 13.90\% to 6.60\%, and round-40 recall rises from 22.01\% to 26.85\%. Yet the maximum honest score exceeds $d_+$ in 16 SA rounds and crosses the outer cutoff once. Each count refers to rounds with a threshold crossing. Several clients can cross in a single round. This example shows why unusually strong agreement cannot serve as an attacker label.

\section{Partial Participation and Domain Extension}
\label{sec:extension}
\begin{table*}[!t]
\centering
\caption{Two-seed extensions. Columns give macro recall (\%) and the mean within-run minimum class recall (Min). All includes clean data. Attack excludes it. Angle and Labels refer to the fixed-angle and label-reversal tests. Bold marks the best macro mean in each column.}
\label{tab:ext}
\small
\begin{tabular*}{.95\textwidth}{@{\extracolsep{\fill}}lrrrrrrr@{}}
\toprule
CIFAR-10, $m/K=10/50$ & Clean & Flip $-3$ & ALIE & Angle & All & Attack & Min\\
\midrule
FedAvg & \textbf{49.76} & 29.40 & 46.89 & 45.27 & 42.83 & 40.52 & 4.09 \\
VLS variant & 48.06 & 26.08 & 48.02 & 45.25 & 41.85 & 39.78 & 5.35 \\
MZ-$\Delta$ & 49.43 & 32.67 & 47.60 & 43.84 & 43.38 & 41.37 & 3.83 \\
NNM-med & 39.67 & 41.89 & 39.92 & 38.01 & 39.87 & 39.94 & 1.63 \\
FedSALTO & 48.37 & \textbf{49.05} & \textbf{49.82} & \textbf{46.66} & \textbf{48.47} & \textbf{48.51} & 9.58 \\
 
\midrule
PathMNIST, $m/K=10/10$ & Clean & Flip $-1$ & ALIE & Labels & All & Attack & Min\\
\midrule
FedAvg & \textbf{67.02} & 53.20 & 61.77 & 58.31 & 60.07 & 57.76 & 13.87 \\
VLS variant & 64.05 & 52.93 & 57.20 & 57.35 & 57.88 & 55.83 & 5.30 \\
MZ-$\Delta$ & 66.77 & 54.28 & \textbf{61.98} & 58.43 & \textbf{60.36} & 58.23 & 13.32 \\
NNM-med & 55.77 & 48.05 & 61.24 & 52.19 & 54.31 & 53.83 & 0.00 \\
FedSALTO & 58.49 & \textbf{59.55} & 59.35 & \textbf{59.42} & 59.20 & \textbf{59.44} & 9.05 \\
 
\bottomrule
\end{tabular*}
\end{table*}
\fullfig{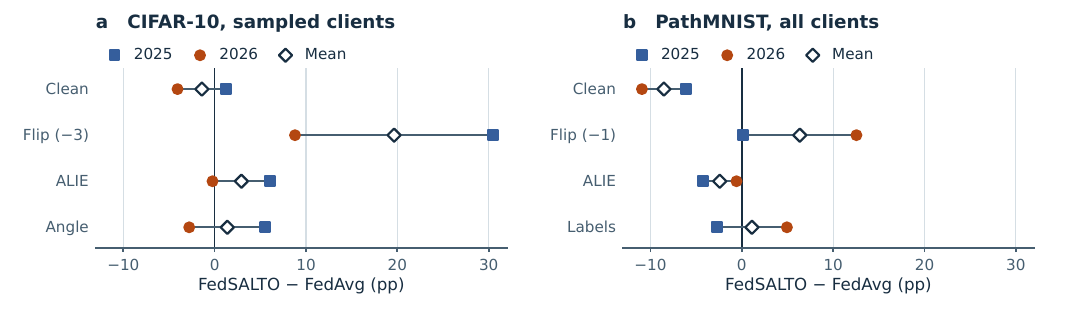}{Seed dependence of transfer results. Each segment joins the two paired differences for one condition. Diamonds mark their arithmetic mean. Positive values favor FedSALTO. Both datasets use the same horizontal scale. Neither the segments nor the diamonds represent uncertainty intervals.}{fig:transfer}

\subsection{Fifty Clients and a Changing Attacker Count}
On CIFAR-10 with ten of fifty clients per round, FedSALTO leads the compared methods in attack mean and trails FedAvg by 1.40 pp on clean data (Table~\ref{tab:ext}). The average attack advantage over FedAvg is 7.99 pp. Amplified sign reversal contributes 19.65 pp, versus 2.93 pp for ALIE and 1.39 pp for the fixed-angle test. Averaging all four conditions gives a 5.64 pp gain. Removing amplified reversal leaves just 0.98 pp across the three remaining conditions. Across the remaining two attacks alone the advantage is 2.16 pp.

The two seeds give different accounts of the smaller effects (Fig.~\ref{fig:transfer}). For example, under the fixed-angle test the changes are $+5.56$ and $-2.78$ pp. Minimum class recall provides a complementary result. All eight FedSALTO runs have positive minimum recall, ranging from 4.20\% to 14.20\%, with a mean of 9.58\% versus 4.09\% for FedAvg. This pattern is specific to the tested partitions.

If $J$ denotes the number of designated clients in one cohort, then
\begin{equation}
 \Pr(J\geq5)=\sum_{j=5}^{10}
 \frac{\binom{10}{j}\binom{40}{10-j}}{\binom{50}{10}}
 \simeq 0.01813 .
\end{equation}
Across the two distinct schedules, the counts for $J=0,\ldots,5$ are 7, 66, 68, 37, 19, and 3. Thus 59 of 200 draws exceed a nominal budget of two attackers and three draws lack a strict honest majority. These schedules are reused across methods and conditions. The histogram counts designated clients even in clean runs. It does not count actual attacks there.

\begin{table}[!t]
\centering\caption{FedSALTO counters and measured time. Columns count which term sets $b$, then report server milliseconds per round, the server share of measured time, and the total client-plus-server time ratio relative to FedAvg.}
\label{tab:time}
\footnotesize
\begin{tabular*}{\columnwidth}{@{\extracolsep{\fill}}lrrrrr@{}}
\toprule
Dataset & $0.5s$ & $3a$ & ms & Share & Ratio\\
\midrule
CIFAR-100 & 1,259 & 241 & 86.1 & 1.22\% & $1.42\times$ \\
CIFAR-10 & 170 & 630 & 112.6 & 1.66\% & $1.32\times$ \\
PathMNIST & 134 & 346 & 110.9 & 1.61\% & $1.32\times$ \\
 
\bottomrule
\end{tabular*}
\end{table}
\subsection{PathMNIST Shows a Clean-Data Cost}
On PathMNIST, FedSALTO averages 59.20\% versus 60.07\% for FedAvg. The attack-only average favors FedSALTO by 1.68 pp. This hides a gain of 6.35 pp under sign reversal, a loss of 2.42 pp under ALIE, and a gain of 1.11 pp under label reversal. On clean data both seeds lose, by 6.12 and 10.93 pp. The contrast is especially sharp for seed 2026, where clean macro recall falls from 61.45\% to 50.52\% and minimum class recall from 34.80\% to 1.47\%.

FedSALTO's mean minimum class recall is 9.05\%, below FedAvg's 13.87\%. Two of its eight runs have a zero minimum. The narrow range of FedSALTO condition means, 58.49--59.55\%, coexists with large seed differences. In particular, the clean SD is 11.27 pp. These two-seed results reveal a clean-data trade-off on histology patches---likely driven by conservative upper-tail attenuation on lower-heterogeneity rounds---and underscore that artificial Dirichlet partitions do not substitute for multi-hospital clinical validation.

\subsection{Bandwidth Selection and Cost}

The ratio term sets the bandwidth in 83.9\% of CIFAR-100 rounds but only 21.3\% and 27.9\% in the extensions (Table~\ref{tab:time}). Ties count toward the ratio. Selection counts describe the width and say nothing about how many clients were downweighted. No directional fallback was recorded in 2,780 FedSALTO rounds.

Server time accounts for less than 2\% of the recorded sum in all three suites. The extra client work still raises the measured total by roughly 32--42\%. These are serial simulation timers. They exclude data loading, evaluation, and communication. Synchronization at server completion can also charge queued accelerator work to the server. We therefore interpret the measurements as implementation costs, without projecting them to end-to-end latency on a network.

\section{Discussion}\label{sec:history}
\subsection{Which Results Survive a Change of Version?}
A ten-client CIFAR-10 pilot concentrated two rare classes on a small client. In an early experiment, mean recall across that pair of classes was 39.32\% at full participation and 34.84\% at half participation. Five comparators in the same experiment recorded 0.00\% in both settings. The early method lost 3.78 pp to FedAvg on clean Dirichlet data and gained only 0.13 pp on a separate IID test. These properties of the early runs do not establish an IID safeguard or rare-class recovery for the revised system.

A subsequent implementation introduced the band but used hard masking even for single-label clients. Table~\ref{tab:old} gives its results on two suites. Replaying the earlier fifty-client splits reveals one single-label client in seed 42 with 2,470 examples and another in seed 777 with 25 examples. Both were sampled in 22 of 100 rounds. Neither revised fifty-client seed has a singleton in the reconstruction. Combining the two sets of seeds would obscure a meaningful change in which clients can learn from their labels.

\begin{table}[!t]
\centering\caption{Development results only. Three-seed macro recall (\%) for the earlier hard-mask client and contemporaneous comparators. The two columns use different attack panels. A dash denotes an unevaluated method.}
\label{tab:old}
\footnotesize
\begin{tabular*}{\columnwidth}{@{\extracolsep{\fill}}lrr@{}}
\toprule
Implementation & CIFAR-10, 50 clients & PathMNIST\\
\midrule
FedAvg & 31.05 & 57.87 \\
NTD variant & 33.29 & 54.68 \\
Multi-Krum & 30.62 & 44.08 \\
Trimmed mean & 34.97 & --- \\
NNM-med & 37.81 & 50.70 \\
AWA variant & 34.83 & 57.28 \\
Early band & 45.34 & 59.40 \\
 
\bottomrule
\end{tabular*}
\end{table}
The earlier CIFAR-10 panel contains clean, amplified reversal, ALIE, a $-0.5\mu_H$ inner-product attack, and label reversal. The earlier PathMNIST panel uses the same four conditions as the revised panel. For pathology the early advantage over FedAvg is 1.54 pp, compared with $-0.87$ pp after revision. As a sensitivity check only, pooling the two versions gives a gain of 0.57 pp with positive differences in just two of five seed averages. Removing seed 123 changes this to $-2.10$ pp. The change in sign cautions against inferring transfer from a pooled mean.

CIFAR-100 also illustrates the danger of replacing individual cells across versions. The earliest five-condition file averages 14.11\%. Later band runs revisit just sign reversal and ALIE, increasing those means from 12.27\% and 11.17\% to 16.91\% and 17.87\%. The revised evaluation in Table~\ref{tab:main} uses one implementation throughout. None of the developmental conditions are counted as additional replications of that table.

\subsection{What Would Distinguish the Explanations?}
At least three mechanisms could explain the main interaction. Restricting the supervised gradient changes the relative scale of classifier and backbone updates. Square-root weighting changes the influence of clients whose sizes differ by orders of magnitude. Finally, the upper ramp can remove coordinated vectors that the lower ramp accepts. The five-seed comparison identifies a joint effect of these choices. It cannot assign a separate share of the improvement to each.

The most direct test would keep $L_i$ fixed, toggle $U_i$ across matched training runs, and log $q_i,U_i,c_i$ and per-class predictions. Proposition~\ref{prop:mass} then gives a diagnostic for every round. Track $u_G-u_{\bar G}$ separately for attackers and for honest holders of scarce labels. A negative attacker contrast together with a negative specialist contrast would expose a conflict hidden by aggregate recall. Replaying both weight rules on the same updates would measure immediate displacement. Paired training would separately measure the accumulated effect through the model and history.

\subsection{Scope and Limitations}
We highlight five boundaries of our current study:
(i)~all revised experiments use a single scratch-trained vision backbone (ResNet-18 with group normalization), a single Dirichlet concentration ($\alpha = 0.1$), fixed attacker identities, and modest round budgets; extending FedSALTO to large pretrained Vision Transformers or language models remains future work;
(ii)~on CIFAR-100, the simpler MAD-only bandwidth ($b = 3a$) exceeds the combined band by $0.20$~pp ($18.62\%$ vs.\ $18.42\%$) and the ratio-only rule ($b = 0.5s$) trails by $0.08$~pp, though cross-dataset telemetry shows both terms actively set the band across suites;
(iii)~our theoretical results (Propositions~\ref{prop:grad}--\ref{prop:mass} and the clipping bounds in Section~IV-C) are conditional within-round identities rather than asymptotic convergence or worst-case Byzantine guarantees, and the protocol assumes honest reporting of client sample counts $n_i$ (if an attacker can forge unbounded $n_i$, the $\sqrt{n_i}$ factor must be capped);
(iv)~the fixed-angle perturbation test incurs a $-1.71$~pp drop relative to clean training on 50-client CIFAR-10 ($46.66\%$ vs.\ $48.37\%$) and does not yet evaluate a fully adaptive adversary optimizing jointly against both realized references, the gate \eqref{eq:gate}, and its history; and
(v)~the 50-client CIFAR-10 and PathMNIST extensions cover two seeds each, with PathMNIST exhibiting a clean-data penalty that warrants broader multi-seed validation on realistic multi-site cohorts.

\section{Conclusion}
Robust aggregation and non-IID local optimization cannot be designed in isolation. Across five paired CIFAR-100 partitions, a support-aware client objective that improves clean accuracy collapses under sign reversal with ordinary averaging ($-7.58$ pp), yet outperforms cross-entropy by $+7.50$ pp when paired with FedSALTO's two-sided server---a consistent $+15.08$ pp co-design interaction across all five seeds. Under coordinated ALIE mean-shift attacks, adding the upper alignment ramp resolves the hyper-alignment blind spot of one-sided filters in every seed, consistent with our exact selective-attenuation identity (Proposition~\ref{prop:mass}). At the same time, our ablations and transfer extensions highlight important practical boundaries: a pure MAD bandwidth performs slightly better on CIFAR-100, extreme Dirichlet splits create a coverage--robustness trade-off when attackers hold scarce classes, and two-seed PathMNIST runs exhibit a clean-data penalty. Together, these findings argue for co-designing and jointly evaluating client objectives and server filters across both clean and adversarial regimes while tracking class-level support.

\appendices
\section{Reproduction Details}\label{app:repro}
\subsection{Splits and Preprocessing}
A NumPy generator seeded with 42 shuffles each CIFAR training class. Its first 90\% form a candidate pool. For PathMNIST the pool is a permutation of each official training class. For each experiment seed, a new generator processes the classes in order. For each class it permutes the pool, selects the quota, draws the Dirichlet vector, floors allocations, and assigns leftover examples to the largest component. For any empty client, the last example of the current largest client is reassigned. The participation generator uses the experiment seed plus 999, drawing without replacement within a round. Client visits are in sorted index order.

Images are scaled to $[0,1]$. Channel means and standard deviations are applied in red, green, blue order.
\begin{center}
\footnotesize
\begin{tabular}{@{}llrrr@{}}
\toprule
Dataset & Statistic & Red & Green & Blue\\
\midrule
CIFAR-10 & Mean & 0.4914 & 0.4822 & 0.4465\\
          & SD   & 0.2470 & 0.2435 & 0.2616\\
CIFAR-100 & Mean & 0.5071 & 0.4867 & 0.4408\\
          & SD   & 0.2675 & 0.2565 & 0.2761\\
\bottomrule
\end{tabular}
\end{center}
 PathMNIST inputs are reflect-padded from $28$ to $32$ pixels per side and standardized with mean and scale 0.5. Each training batch shares a horizontal flip decision (probability 0.5) and a random crop offset. Cropping follows four-pixel reflection padding. Evaluation uses neither augmentation. Group normalization uses eight groups. The runner enables bfloat16 autocast on supported CUDA devices. A fixed seed does not ensure identical results across accelerators and libraries.

\subsection{Single-Label Diagnostic}
\begin{table}[!t]
\centering\caption{One-epoch CIFAR-10 update norms for seed 42. Each observed label contributes 100 examples. Only the singleton branch changes between the two SA variants.}
\label{tab:unit}
\footnotesize
\begin{tabular*}{\columnwidth}{@{\extracolsep{\fill}}rrrr@{}}
\toprule
$|S_i|$ & CE & Hard mask & Revised SA\\
\midrule
1 & 0.124630 & 0.001399 & 0.124654 \\
2 & 0.190286 & 0.041912 & 0.041912 \\
9 & 0.204758 & 0.185430 & 0.185430 \\
10 & 0.184670 & 0.184670 & 0.184670 \\
 
\bottomrule
\end{tabular*}
\end{table}
Table~\ref{tab:unit} measures the norm of a local change after one epoch from the same initial weights. A one-class hard mask eliminates the supervised gradient. The distillation gradient also vanishes at exact teacher agreement, though weight decay can still move the parameters. Soft scaling restores a substantial update. Matching the norm of a CE update does not establish its direction or its value for generalization.

\section{Comparator Specifications}\label{app:compare}
\emph{VLS variant.} The local code subtracts $0.5 n_{ic}^{-1/4}$ from logits of present classes with count $n_{ic}$, uses zero margin otherwise, and adds temperature-two distillation over absent classes when at least two are absent. It also adds $\sum_{c\ne y}p_{ic}\soft(z)_c$. This probability penalty is invariant to a common shift in logits and differs from the log-based term in FedVLS \cite{vls}. The server uses sample weights.

\emph{MZ-model and MZ-$\Delta$.} On full models $\theta_t+\Delta_i$ or deltas $\Delta_i$, respectively, compute cosine distances $d_i$ to the coordinate median vector, $d_0=\med_i d_i$, and $a_d=\med_i|d_i-d_0|$. Retain clients with $0.6745|d_i-d_0|/a_d\leq3.5$ and average by sample count. Keep all if $a_d\leq10^{-8}$ or if none pass. Kang et al.\ \cite{kang} use a threshold of 3.0 and a standard-deviation fallback. The results here concern the stated variants.

\emph{NNM-med.} With $m=10$, replace each delta by the mean of its eight nearest deltas in Euclidean distance, allowing the query itself, then take a coordinate median. This is an instance of mixing and robust aggregation \cite{nnm,ro}. The neighbor count stays fixed even when more than two attackers participate.

\emph{Development comparators.} The earlier NTD run uses CE plus non-target distillation at temperature 3 and unit coefficient. Multi-Krum sums the six nearest other squared distances and averages the six lowest-scoring updates. The trimmed mean removes two entries at each tail of each coordinate. The AWA variant minimizes negative mean cosine agreement with the aggregate plus squared distance from sample weights, using 20 Adam steps on weight logits. Its objective differs from FedAWA \cite{awa}.

\section*{Data and Code Availability}
All experiments use the publicly available CIFAR-10, CIFAR-100, and PathMNIST datasets cited above. The accompanying reproduction package%
\ifanonymous
\ (to be released upon publication)%
\else
\ (\url{https://github.com/kamranullahafaq/FedSALTO})%
\fi
\ provides the complete training and evaluation scripts, fixed random seeds, preprocessing and Dirichlet partitioning specifications, round-level mechanism traces, per-seed result logs, and analysis scripts required to reproduce all reported tables and figures.

\IEEEtriggeratref{18}
\bibliographystyle{IEEEtran}
\bibliography{references}

% Generated by IEEEtran.bst, version: 1.14 (2015/08/26)
\begin{thebibliography}{10}
\providecommand{\url}[1]{#1}
\csname url@samestyle\endcsname
\providecommand{\newblock}{\relax}
\providecommand{\bibinfo}[2]{#2}
\providecommand{\BIBentrySTDinterwordspacing}{\spaceskip=0pt\relax}
\providecommand{\BIBentryALTinterwordstretchfactor}{4}
\providecommand{\BIBentryALTinterwordspacing}{\spaceskip=\fontdimen2\font plus
\BIBentryALTinterwordstretchfactor\fontdimen3\font minus
  \fontdimen4\font\relax}
\providecommand{\BIBforeignlanguage}[2]{{%
\expandafter\ifx\csname l@#1\endcsname\relax
\typeout{** WARNING: IEEEtran.bst: No hyphenation pattern has been}%
\typeout{** loaded for the language `#1'. Using the pattern for}%
\typeout{** the default language instead.}%
\else
\language=\csname l@#1\endcsname
\fi
#2}}
\providecommand{\BIBdecl}{\relax}
\BIBdecl

\bibitem{alie}
M.~Baruch, G.~Baruch, and Y.~Goldberg, ``A little is enough: Circumventing
  defenses for distributed learning,'' in \emph{Advances in Neural Information
  Processing Systems}, vol.~32, 2019.

\bibitem{avg}
B.~McMahan, E.~Moore, D.~Ramage, S.~Hampson, and B.~{Ag{\"u}era y Arcas},
  ``Communication-efficient learning of deep networks from decentralized
  data,'' in \emph{Proc. AISTATS}, 2017, pp. 1273--1282.

\bibitem{scaffold}
S.~P. Karimireddy, S.~Kale, M.~Mohri, S.~Reddi, S.~Stich, and A.~T. Suresh,
  ``{SCAFFOLD}: Stochastic controlled averaging for federated learning,'' in
  \emph{Proc. ICML}, 2020, pp. 5132--5143.

\bibitem{rs}
X.-C. Li and D.-C. Zhan, ``{FedRS}: Federated learning with restricted softmax
  for label distribution non-{IID} data,'' in \emph{Proc. ACM SIGKDD}, 2021,
  pp. 995--1005.

\bibitem{menon}
A.~K. Menon, S.~Jayasumana, A.~S. Rawat, H.~Jain, A.~Veit, and S.~Kumar,
  ``Long-tail learning via logit adjustment,'' in \emph{Proc. ICLR}, 2021.

\bibitem{lc}
J.~Zhang, Z.~Li, B.~Li, J.~Xu, S.~Wu, S.~Ding, and C.~Wu, ``Federated learning
  with label distribution skew via logits calibration,'' in \emph{Proc. ICML},
  2022, pp. 26\,330--26\,346.

\bibitem{ntd}
G.~Lee, M.~Jeong, Y.~Shin, S.~Bae, and S.-Y. Yun, ``Preservation of the global
  knowledge by not-true distillation in federated learning,'' in \emph{Advances
  in Neural Information Processing Systems}, vol.~35, 2022.

\bibitem{vls}
K.~Guo, Y.~Ding, J.~Liang, Z.~Wang, R.~He, and T.~Tan, ``Exploring vacant
  classes in label-skewed federated learning,'' in \emph{Proc. AAAI Conf.
  Artificial Intelligence}, vol.~39, no.~16, 2025, pp. 16\,960--16\,968.

\bibitem{krum}
P.~Blanchard, E.~M. {El Mhamdi}, R.~Guerraoui, and J.~Stainer, ``Machine
  learning with adversaries: {Byzantine} tolerant gradient descent,'' in
  \emph{Advances in Neural Information Processing Systems}, vol.~30, 2017.

\bibitem{yin}
D.~Yin, Y.~Chen, K.~Ramchandran, and P.~Bartlett, ``{Byzantine}-robust
  distributed learning: Towards optimal statistical rates,'' in \emph{Proc.
  ICML}, 2018, pp. 5650--5659.

\bibitem{ipm}
C.~Xie, O.~Koyejo, and I.~Gupta, ``Fall of empires: Breaking
  {Byzantine}-tolerant {SGD} by inner product manipulation,'' in \emph{Proc.
  35th Conf. Uncertainty in Artificial Intelligence}, ser. PMLR, vol. 115,
  2020, pp. 261--270.

\bibitem{nnm}
Y.~Allouah, S.~Farhadkhani, R.~Guerraoui, N.~Gupta, R.~Pinot, and J.~Stephan,
  ``Fixing by mixing: A recipe for optimal {Byzantine ML} under
  heterogeneity,'' in \emph{Proc. AISTATS}, 2023, pp. 1232--1300.

\bibitem{ro}
Y.~Allouah, S.~Farhadkhani, R.~Guerraoui, N.~Gupta, R.~Pinot, G.~Rizk, and
  S.~Voitovych, ``{Byzantine}-robust federated learning: Impact of client
  subsampling and local updates,'' in \emph{Proc. ICML}, 2024, pp. 1078--1114.

\bibitem{boba}
W.~Bao, J.~Wu, and J.~He, ``{BOBA}: {Byzantine}-robust federated learning with
  label skewness,'' in \emph{Proc. AISTATS}, 2024, pp. 892--900.

\bibitem{trust}
X.~Cao, M.~Fang, J.~Liu, and N.~Z. Gong, ``{FLTrust}: {Byzantine}-robust
  federated learning via trust bootstrapping,'' in \emph{Proc. NDSS}, 2021.

\bibitem{fools}
C.~Fung, C.~J.~M. Yoon, and I.~Beschastnikh, ``The limitations of federated
  learning in {Sybil} settings,'' in \emph{Proc. 23rd Int. Symp. Research in
  Attacks, Intrusions and Defenses (RAID)}, 2020, pp. 301--316.

\bibitem{awa}
C.~Shi, H.~Zhao, B.~Zhang, M.~Zhou, D.~Guo, and Y.~Chang, ``{FedAWA}: Adaptive
  optimization of aggregation weights in federated learning using client
  vectors,'' in \emph{Proc. IEEE/CVF CVPR}, 2025.

\bibitem{parsa}
J.~Parsa, A.~H. Daghestani, A.~M.~H. Teixeira, and M.~Johansson,
  ``{Byzantine}-robust federated learning with learnable aggregation weights,''
  in \emph{Proc. ICLR}, 2026.

\bibitem{kang}
T.-W. Kang, J.-W. Park, C.-Y. Park, C.-B. Sim, S.-H. Jung, H.-S. Lee, and C.-S.
  Shin, ``{MAD}-based update filtering for non-{IID} federated learning:
  Robustness analysis under poisoning attacks,'' \emph{IEEE Access}, vol.~14,
  pp. 118\,452--118\,463, 2026, doi: 10.1109/ACCESS.2026.3719290.

\bibitem{secure}
K.~Bonawitz, V.~Ivanov, B.~Kreuter, A.~Marcedone, H.~B. McMahan, S.~Patel,
  D.~Ramage, A.~Segal, and K.~Seth, ``Practical secure aggregation for
  privacy-preserving machine learning,'' in \emph{Proc. ACM CCS}, 2017, pp.
  1175--1191.

\bibitem{cifar}
A.~Krizhevsky, ``Learning multiple layers of features from tiny images,''
  University of Toronto, Toronto, ON, Canada, Tech. Rep., 2009.

\bibitem{med}
J.~Yang, R.~Shi, D.~Wei, Z.~Liu, L.~Zhao, B.~Ke, H.~Pfister, and B.~Ni,
  ``{MedMNIST v2}---a large-scale lightweight benchmark for {2D} and {3D}
  biomedical image classification,'' \emph{Scientific Data}, vol.~10, no.~1,
  2023, art. no. 41.

\bibitem{hsu}
T.-M.~H. Hsu, H.~Qi, and M.~Brown, ``Measuring the effects of non-identical
  data distribution for federated visual classification,'' arXiv:1909.06335,
  2019.

\bibitem{resnet}
K.~He, X.~Zhang, S.~Ren, and J.~Sun, ``Deep residual learning for image
  recognition,'' in \emph{Proc. IEEE CVPR}, 2016, pp. 770--778.

\bibitem{gn}
Y.~Wu and K.~He, ``Group normalization,'' in \emph{Proc. ECCV}, 2018, pp.
  3--19.

\end{thebibliography}
\end{document}